\documentclass[11pt]{article}

\usepackage[final]{acl}

\usepackage{times}
\usepackage{latexsym}

\usepackage[T1]{fontenc}

\usepackage[utf8]{inputenc}

\usepackage{microtype}

\usepackage{inconsolata}

\usepackage{graphicx}

\usepackage{hyperref}
\usepackage{url}
\usepackage{booktabs}

\usepackage{lineno}

\definecolor{darkblue}{rgb}{0, 0, 0.5}
\hypersetup{colorlinks=true, citecolor=darkblue, linkcolor=darkblue, urlcolor=darkblue}

\usepackage[breakable,skins]{tcolorbox}
\usepackage{alltt}

\hypersetup{
	colorlinks=true,
	urlcolor=magenta,
}

\tcbset{
  assistantbox/.style={
    width=400.18663pt,
    top=10pt,
    colback=black!05,
    colframe=assistantcolor,
    colbacktitle=black!50,
    enhanced,
    center,
    attach boxed title to top left={yshift=-0.1in,xshift=0.15in},
    boxed title style={boxrule=0pt,colframe=white,},
  }
}

\tcbset{
  userbox/.style={
    width=400.18663pt,
    top=10pt,
    colback=black!05,
    colframe=usercolor,
    colbacktitle=black!50,
    enhanced,
    center,
    attach boxed title to top left={yshift=-0.1in,xshift=0.15in},
    boxed title style={boxrule=0pt,colframe=white,},
  }
}

\tcbset{
  aibox/.style={
    width=400.18663pt,
    top=10pt,
    colback=black!05,
    colframe=black!20,
    colbacktitle=black!50,
    enhanced,
    center,
    attach boxed title to top left={yshift=-0.1in,xshift=0.15in},
    boxed title style={boxrule=0pt,colframe=white,},
  }
}

\tcbset{
  aiboxbreakable/.style={
    width=400.18663pt,
    top=10pt,
    colback=black!05,
    colframe=black!20,
    colbacktitle=black!50,
    enhanced,
    center,
    breakable,
    attach boxed title to top left={yshift=-0.1in,xshift=0.15in},
    boxed title style={boxrule=0pt,colframe=white,},
  }
}

\newtcolorbox{AssistantBox}[2][]{assistantbox,title=#2,#1}
\newtcolorbox{UserBox}[2][]{userbox,title=#2,#1}
\newtcolorbox{AIBox}[2][]{aibox,title=#2,#1}
\newtcolorbox{AIBoxBreak}[2][]{aiboxbreakable,title=#2,#1}

\usepackage{threeparttable}
\usepackage{amsmath}

\usepackage{xcolor}

\usepackage{amsmath,amssymb}
\usepackage{xcolor}
\usepackage{graphicx}
\usepackage{tikz}
\usetikzlibrary{arrows.meta,positioning,fit,calc}

\usepackage{listings}
\usepackage{xcolor}
\usepackage{caption}
\usepackage{float}

\usepackage{multirow}

\usepackage{xcolor}

\usepackage{pifont}
\newcommand{\xmark}{\ding{55}}
\newcommand{\cross}{\textcolor{red}{\xmark}}
\colorlet{Mycolor1}{green!100}
\newcommand{\cmark}{\textcolor{Mycolor1}{\ding{51}}}

\usepackage{subcaption}

\definecolor{commentgray}{rgb}{0.5, 0.5, 0.5}
\definecolor{keywordblue}{rgb}{0.29, 0.56, 0.85}
\definecolor{funcgold}{rgb}{0.83, 0.63, 0.09}
\definecolor{argorange}{rgb}{0.79, 0.48, 0.35}
\definecolor{linenumscolor}{rgb}{0.65, 0.65, 0.65}
\definecolor{codebg}{rgb}{0.97, 0.97, 0.97}
\definecolor{guttercolor}{rgb}{0.93, 0.93, 0.93}

\lstdefinestyle{pythonstyle}{
    language=Python,
    backgroundcolor=\color{codebg},
    basicstyle=\ttfamily\small,
    commentstyle=\color{commentgray},
    keywordstyle=\color{keywordblue},
    stringstyle=\color{funcgold},
    numberstyle=\tiny\color{linenumscolor},
    numbers=left,
    numbersep=10pt,
    frame=tb,                  
    framerule=1pt,
    rulecolor=\color{black},
    showstringspaces=false,
    tabsize=4,
    breaklines=true,
    captionpos=b,              
}

\title{
 \vspace{-20pt}
  \makebox[\linewidth][l]{\includegraphics[height=0.75cm]{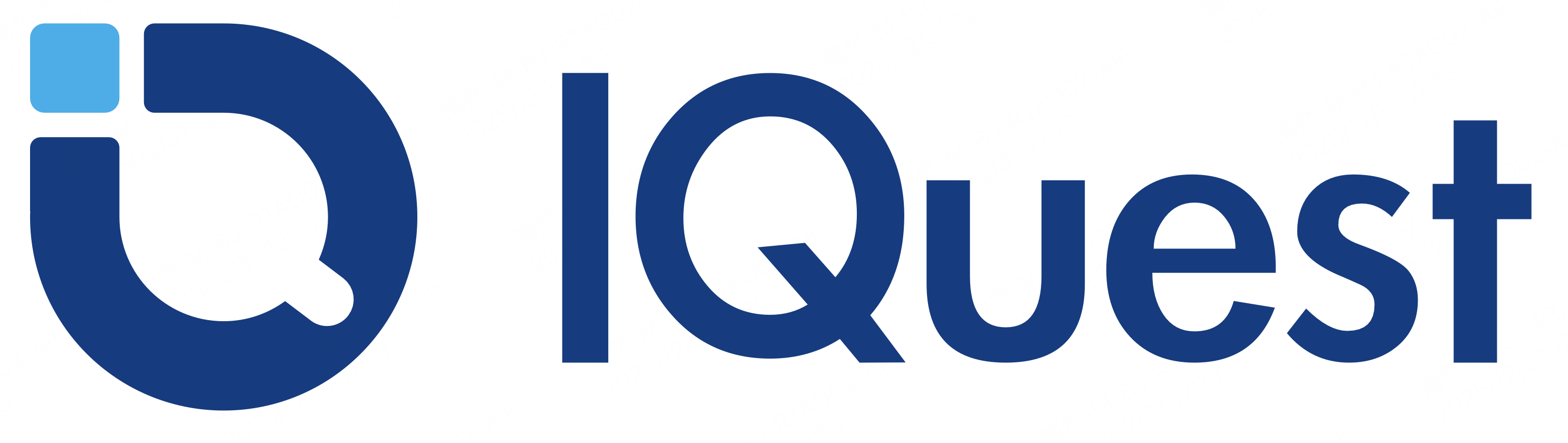}}\\[-10pt]
  \rule{\linewidth}{0.1pt}\\[5pt]
  DECoR: Boosting Coding LLMs Through Disciplined and Scalable Code Pre-Training Data Comment Rewriting
}

\author{
  Haau-Sing Li\textsuperscript{1,2,3} \qquad Ruizhe Jiang\textsuperscript{7} \qquad Yongchi Zhao\textsuperscript{7} \qquad Xiaosen Zheng\textsuperscript{5} \\
  \bf Man Ho Lam\textsuperscript{6} \qquad Hongxin Li\textsuperscript{3} \qquad Junhang Cheng\textsuperscript{4} \qquad Tianyu Zheng\textsuperscript{3}\\
  \bf Jian Yang\textsuperscript{4}\thanks{\ Corresponding author.} \qquad Bryan Dai\textsuperscript{3}\\
  \textsuperscript{1}TU Darmstadt \qquad \textsuperscript{2}ELLIS \qquad
  \textsuperscript{3}IQuest Research \qquad
  \textsuperscript{4}Beihang University \\
  \textsuperscript{5}Singapore Management University \qquad
  \textsuperscript{6}Chinese University of Hong Kong \qquad \textsuperscript{7}Independent \\
  \texttt{haausing.l@gmail.com}
}

\begin{document}
\maketitle
\begin{abstract}

Code large language models (LLMs) are commonly pre-trained on corpora that include code-related natural language (NL) to strengthen text-code alignment. Code comments provide this alignment signal directly within source files, but large-scale code corpora are often sparsely or poorly commented. We propose \textbf{D}isciplined and \textbf{E}fficient \textbf{Co}de Pre-Training Data \textbf{R}ewriting (\textbf{DECoR}), a pipeline for enriching comments in code pre-training data. DECoR constructs rewriting supervision from well-documented code and trains a 1.5B-parameter rewriter with reinforcement learning (RL). The reward combines an LLM judge's assessment of the comments with a penalty for edits to the underlying Python. During RL, the rewriter learns to document parameters and return values in structured comments. Applying DECoR to code pre-training corpora produces approximately 52B tokens of comment-enriched data. In from-scratch experiments with 1B and 30B-A3B models, DECoR yields the largest gains on BigCodeBench. On the Stack, the 1B model outperforms both baselines on BigCodeBench at a fixed token budget and at checkpoints near the first four epoch boundaries. The baselines use either the original data or rewrites from a model trained with supervised fine-tuning. Longer rewrites change how often the model sees each file within a token budget, making it difficult to isolate the effects of comment content, length, and repetition. See our GitHub repository\footnote{\url{https://github.com/lhaausing/decor}} for data and code.

\end{abstract}


\section{Introduction}

Pre-training corpora for code large language models (LLMs) often mix source code with programming-related natural language (NL)~\citep{li2023starcoder,guo2024deepseekcoderlargelanguagemodel}. \citet{huang-etal-2025-opencoder} and \citet{seed2025seedcoder} both include code-related web text in their pre-training corpora. \citet{qwen2025qwen25technicalreport} curate a text--code corpus from Common Crawl that includes documentation, tutorials, and blogs. Comments offer an alternative source of alignment between NL and programming languages (PL) within the source files themselves.

\begin{figure*}[t]
  \centering
  \includegraphics[width=0.6\linewidth]{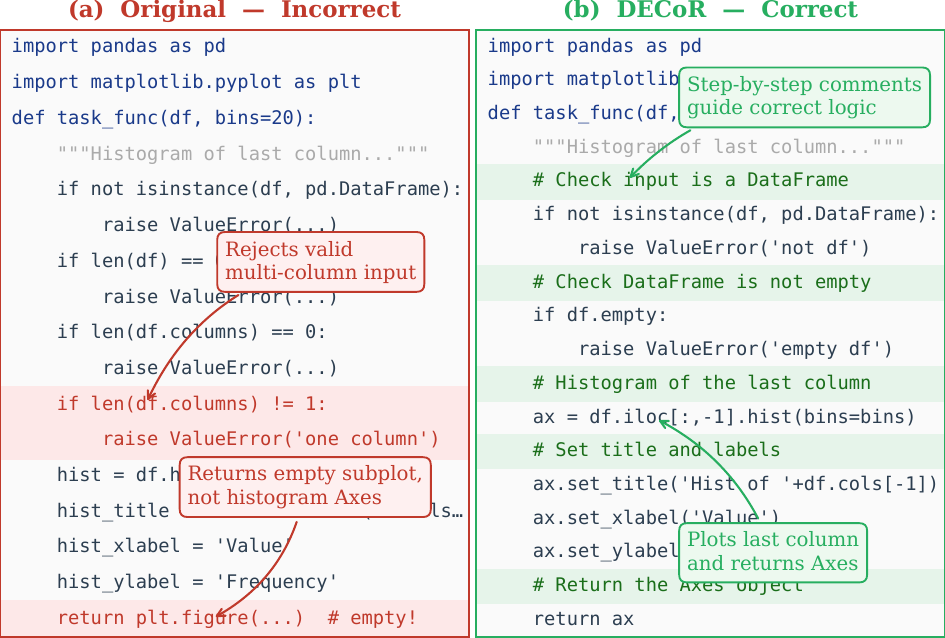}
  \caption{
      Excerpts from two model solutions to a task that asks for a histogram of the last DataFrame column.
      \textbf{(a)}~The model trained on original files rejects inputs with multiple columns and returns a new figure.
      \textbf{(b)}~The model trained on DECoR files selects the last column and returns the histogram axes.
  }
  \label{fig:comment_rewrite_example}
\end{figure*}

Comments explicitly connect human intent to program logic. \citet{song2024code} find that comments account for 21.9\% of non-whitespace characters in the Python portion of the StarCoder corpus. They use supervised fine-tuning (SFT) to train a model to augment those comments. The gap between the \emph{potential} supervisory value of comments and their \emph{actual} quality in pre-training corpora motivates a natural question: \emph{can we systematically amplify the text-code alignment signal already within code data by improving its comments?}

Answering this question requires data operations disjoint from the filtering pipelines that currently dominate code data curation~\citep{li2023starcoder,guo2024deepseekcoderlargelanguagemodel,huang-etal-2025-opencoder,seed2025seedcoder}. Filtering decides \emph{which files} to keep; improving comments demands transforming \emph{what is inside} the files kept. This points to \emph{rewriting}, i.e., transforming data in place rather than discarding it.

For natural language pre-training data, large-scale rewriting pipelines are well established~\citep{maini2024rephrasing,su2024nemotron,nguyen2025recycling,yu2026repro,maini2025beyondweb}. For code, \citet{song2024code} augment comments before continued pre-training. We ask how the choice of rewriter affects models trained from scratch. \citet{fujii2026swallow} prompt an LLM to rewrite full code files without a hard preservation constraint. Their approach leads to lower MBPP scores in our preliminary reproduction (Appendix~\ref{app:swallow_degradation}). These results motivate a rewriter that improves comments while discouraging changes to the surrounding code.

This tension motivates two design principles that underpin our approach. The first is \textbf{discipline}: the rewriter should leave executable code intact, since an unintended edit can change what the program does. The second is \textbf{quality optimization through exploration}: the rewriter should explore the space of high-quality comments under the guidance of a multi-dimensional quality signal. This draws on our central hypothesis that NL comments serve as a \emph{latent supervision channel} during pre-training.

Following these principles, we propose \textbf{D}isciplined and \textbf{E}fficient \textbf{Co}de Pre-Training Data \textbf{R}ewriting (\textbf{DECoR}), a pipeline that trains a compact 1.5B-parameter rewriter with reinforcement learning (RL) to rewrite code comments at scale. Our approach identifies seed code samples with rich, reliable documentation, constructs high-quality supervision for comment rewriting, trains the rewriter, and applies it at scale to transform the code pre-training dataset. Figure~\ref{fig:comment_rewrite_example} shows an example where DECoR flips an incorrect answer by inducing code comments during pre-training. During RL, one reward term penalizes changes to normalized Python and the other scores the comments for correctness, conciseness, structural understanding, inferential depth, and alignment with a reference.

Applying DECoR at scale, we obtain approximately 52 billion tokens of rewritten code data and pre-train 1B and 30B-A3B models from scratch. On BigCodeBench-Full, both models outperform their counterparts trained on the original data and on SFT rewrites. Analysis of the RL training dynamics reveals an emergent two-phase behavior: the rewriter first increases comment diversity, then spontaneously develops structured documentation conventions without being explicitly instructed to do so. This emergent behavior is entirely absent in the SFT rewriter.

Our contributions are: 
\begin{enumerate}
    \item We propose DECoR, a scalable and disciplined pipeline for code comment rewriting that produces approximately 52B tokens of augmented pre-training data by training a 1.5B rewriter with reinforcement learning.
    \item We train 1B and 30B-A3B models from scratch on original files, SFT rewrites, and RL rewrites. DECoR yields its largest gains on BigCodeBench. On the Stack, its advantage over both baselines holds at a fixed token budget and at comparable numbers of passes over the source files.
    \item We trace how structured documentation emerges during RL and evaluate the comments that downstream models generate. The training comparisons leave open how much comment content, length, and repeated exposure to the same files each contribute.
\end{enumerate}

\section{Methodology}

\begin{figure*}[t]
    \centering
    \includegraphics[width=1.0\textwidth]{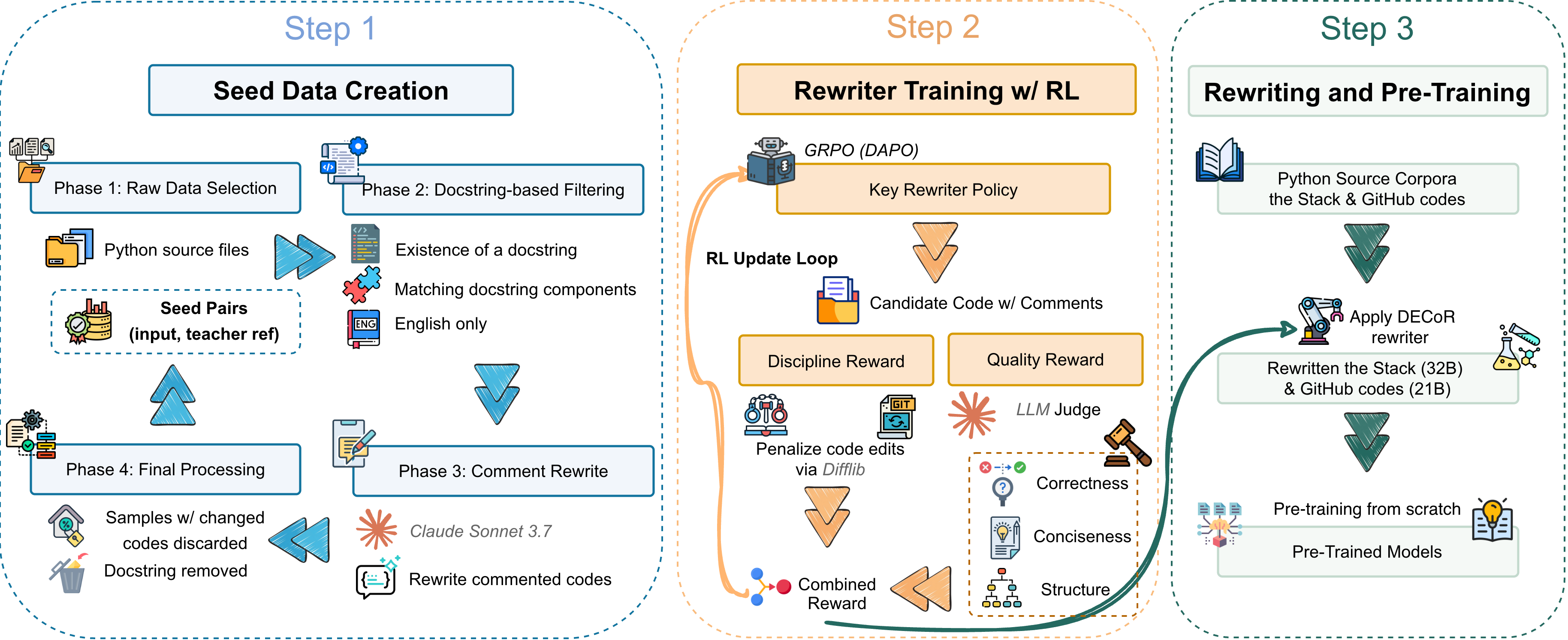}
    \caption{
        \textbf{Training and applying the DECoR comment rewriter.}
        (1) Claude 3.7 Sonnet uses Python docstrings to write inline comments. We keep code-preserving rewrites, then strip docstrings from both the input and the teacher reference.
        (2) We train a 1.5B rewriter with GRPO using two equally weighted rewards. An LLM judge scores candidate comments against the teacher reference, and the discipline reward penalizes changed regions in normalized Python.
        (3) We pre-train models from scratch on the trained rewriter's output.
    }
    \label{fig:rewriting_framework}
\end{figure*}

Figure~\ref{fig:rewriting_framework} shows how we construct training pairs from well-documented Python files, train the DECoR rewriter, and apply it to two pre-training corpora. Python is widely used and lets us evaluate code LLMs on code completion tasks such as writing basic functions or using APIs.

\subsection{Design Rationale}

DECoR follows two principles. First, rewriting must preserve code semantics: modifying executable tokens can introduce subtle errors that are difficult to detect at corpus scale. Our preliminary reproduction of Swallow shows that unconstrained full-code rewriting can reduce MBPP performance (Appendix~\ref{app:swallow_degradation}). We therefore ask the model to rewrite comments and penalize edits to the underlying Python during training. Second, the goal of adding comments is to provide useful NL--PL supervision. Although SFT can imitate a teacher's comment style, it offers limited room to improve beyond the teacher distribution. We instead train the rewriter with RL, combining a code-preservation reward with an LLM-judge reward for comment correctness, conciseness, inference, and structural coherence.

\subsection{Docstring-Based Filtering}

The objective of this step is to derive well-documented code data to create high-quality code comments. We apply the following filtering rules.

\begin{itemize}
    \item \textbf{Existence of a Docstring.} Every class, method, and function in the file should have a parseable docstring\footnote{In practice, we use docstring-parser (\url{https://pypi.org/project/docstring-parser/}).}.
    \item \textbf{Matching Docstring Components.} The docstring's summary and descriptions of parameters, attributes, return or yield values, and exceptions should match the code. We require only a summary for classes.
    \item \textbf{Language.} The docstrings are in English.
\end{itemize}

In early experiments, we also explored filtering file-level code data based on comment density. However, manual inspection revealed that many comments were unrelated to the code, the data frequently lacked step-by-step explanations describing the logic of functions or classes, and the retained subset was prohibitively small.

\subsection{Creating Data for Rewriter Training}

We ask Claude 3.7 Sonnet to create the comments. We use these samples as references for LLM-based judging and as training examples for supervised fine-tuning. At this stage, every sample before rewriting is a code file that includes a detailed docstring for every function and class. Using these docstrings, the teacher is asked to rewrite or add only comments between lines of code. For this seed set, we keep teacher rewrites that pass the code-preservation check. After the teacher writes its comments, we strip docstrings from the 6,240 training and 300 held-out examples for the rewriter\footnote{After these steps, we manually check data quality.}. See the prompt guiding rewriting in Appendix~\ref{app:prompt}.

In preliminary experiments, we also trained models to rewrite docstrings rather than comments. However, this approach did not yield observable performance improvements.

\subsection{Training the Rewriter with RL}\label{sec:rl_reward}

We train the comment rewriter with GRPO~\citep{shao2024deepseekmathgrpo}. For each input file, the training pair provides a teacher rewrite $r$ as a reference. The reference supplies both an example of the desired comments and the code against which we check the candidate. We take the last fenced code block $o_i$ in the model's response. The total reward is zero if this block is missing or empty, or if either $o_i$ or $r$ fails to parse as Python. Otherwise, the two terms receive equal weight:
\begin{equation}
    R = \tfrac{1}{2} R_{\text{quality}} + \tfrac{1}{2} R_{\text{dscp}}.
\end{equation}

\begin{table*}[t]
\footnotesize
\centering
\caption{Comparison of \textbf{DECoR} (ours) against existing methods for code data rewriting. \textbf{Dscp.}\ (Disciplinedness) indicates whether a method constrains edits to the source code. A dash in this column denotes generation without a source program to preserve. DECoR uses a training reward. \textbf{Scal.}\ marks corpus generation with an open-weight base model of at most 2B parameters, our budget for rewriting. \textbf{Size} gives the reported output in examples or tokens. For \citet{jain2023llm}, we count the Code Contests programs they successfully modularize. The rewriters of \citet{song2024code} and \citet{fujii2026swallow} have 7B and 70B parameters, respectively.}
\label{tab:data_comparison}
\begin{tabular}{@{}cccccc@{}}
\toprule
    Method & Training Stage & Size & Dscp. & Scal. & Rewriter Training\\ \midrule
    \citet{jain2023llm} & Post-Training & 92.7K modularized programs  & \cross & \cross & - \\
    SelfCodeAlign~\cite{wei2024selfcodealign} & Post-Training & \textasciitilde 74K pairs  & -- & \cross & - \\
    \citet{song2024code} & Pre-Training & \textasciitilde 15.2B Tokens  & \cmark & \cross & SFT\\
    Swallow-Code~\citep{fujii2026swallow} & Pre-Training & \textasciitilde 16.1B Tokens  & \cross & \cross & -\\
    \textbf{DECoR} (ours) & Pre-Training & \textasciitilde 52B Tokens & \cmark & \cmark & RL\\ \bottomrule
\end{tabular}
\end{table*}

\paragraph{Quality reward.}
A frozen Claude 3.7 Sonnet judge scores the rewritten comments against the reference on a scale from 0 to 5. We divide its score by five. Its rubric covers correctness, conciseness, structural understanding, inferential depth, and reference alignment (Appendix~\ref{app:prompt}).

\paragraph{Discipline reward.}
We parse $o_i$ and $r$ into Python abstract syntax trees and unparse them to a common format. This removes ordinary comments and formatting differences but retains docstrings. We compare the resulting lines with Python's \texttt{difflib} and count the changed regions (hunks) in a unified diff with zero lines of context. With $d$ such regions, the discipline reward is
\begin{equation}
    R_{\text{dscp}} = 1 - \frac{\min(d,10)}{10}.
\end{equation}
One contiguous edit earns 0.9 regardless of how many lines it spans. For example, changing a comparison operator costs as much as replacing several adjacent statements in a single hunk. Ten or more regions reduce the discipline term to zero. A parseable candidate can still earn the quality reward. Appendix~\ref{app:preservation} explains how we handle edits when building the pre-training corpora.

\subsection{Applying the Rewriter at Scale}

We use the rewriter to rewrite the Stack~\citep{Kocetkov2022TheStack} and our internally collected GitHub data. See Table~\ref{tab:data_comparison} for a comparison between DECoR and previous works.
\section{Experimental Settings}

\paragraph{Training the Rewriter.}
We initialize the rewriter from Qwen2.5-Coder-1.5B-Instruct~\citep{qwen2025qwen25technicalreport}.
We use GRPO~\citep{shao2024deepseekmathgrpo} with the asymmetric clipping thresholds of DAPO~\citep{yu2025dapo} (Appendix~\ref{app:training_details}). For the supervised fine-tuning (SFT) baseline, we train the same 1.5B rewriter on the teacher examples.

\paragraph{Rewriting Pre-Training Datasets.}
We use the Python subsets of both corpora. The Original condition uses the source files directly, and both rewriters receive those files with their original docstrings.
We use the Stack~\citep{Kocetkov2022TheStack} after deduplication.
We also use file-level Python data that we collected from open-source GitHub repositories and filtered using rules introduced in OpenCoder~\citep{huang-etal-2025-opencoder}.
We apply both rewriters to each corpus with top-$p=1$ and temperature 1. One pass over the DECoR rewrites contains 32.0B tokens on the Stack and 21.0B on the internal GitHub corpus. Table~\ref{tab:token_counts} gives the corresponding counts for Original and SFT.

\paragraph{Pre-Training with and without Rewriting Code Data.}
For the Stack dataset and GitHub-based data, we train 1B dense and 30B-A3B mixture-of-experts models, respectively, using predefined tokenizers. See Appendix~\ref{app:training_details} for hyperparameters.

\citet{song2024code} and \citet{fujii2026swallow} use continued pre-training. We train our models from scratch because existing base models may already have acquired capabilities relevant to the evaluation benchmarks. Our rewriting focuses primarily on stage-0 pre-training data.

\paragraph{Baselines.} We compare DECoR with the original corpus and with rewrites produced by SFT. Both rewriters generate code along with comments.
We exclude Swallow-Code~\citep{fujii2026swallow} from this comparison because MBPP scores fell in our preliminary experiment on the internal GitHub corpus (Appendix~\ref{app:swallow_degradation}). Within each model size, all three runs consume the same number of training tokens. On the Stack, one pass over the source files takes 22.4B tokens for Original, 24.9B for SFT, and 32.0B for DECoR. At a fixed token budget, models trained on shorter corpora therefore see the same files more often. For the 1B runs, 210B training tokens correspond to about 9.4, 8.4, and 6.6 iterations, respectively.

\paragraph{Evaluation.}
We evaluate checkpoints on Python code generation with HumanEval(+), MBPP(+), and BigCodeBench-Full. We focus on function-level generation. Other benchmarks cover contest problems~\citep{jain2025livecodebench}, repository issues~\citep{jimenez2024swebench}, machine learning competitions~\citep{chan2025mlebench}, and tasks in a terminal~\citep{merrill2026terminalbench}.

\begin{table}[tp]
\centering
\footnotesize
\setlength{\tabcolsep}{4.5pt}
\caption{\textbf{Comment-rewriting rewards for the base model (Qwen2.5-Coder-1.5B-Instruct), the model trained with SFT for 6 epochs, and the model trained with RL.} All metrics are reported as percentages (\%). For each metric, the best result is in \textbf{bold} and the second best is \underline{underlined}.}
\begin{tabular}{llccc}
\toprule
\textbf{Metric} & \textbf{Description} & \textbf{Base} & \textbf{SFT} & \textbf{RL} \\
\midrule
Score ($\uparrow$) (\%) & Final reward & 58.2 & \underline{89.0} & \textbf{95.1} \\
$R_\text{quality}$ ($\uparrow$) (\%) & LLM judge score & 66.8 & \underline{78.7} & \textbf{91.4} \\
$R_\text{dscp}$ ($\uparrow$) (\%) & Discipline reward & 82.8 & \textbf{99.4} & \underline{99.2} \\
\bottomrule
\end{tabular}
\label{tab:rl_results}
\end{table}

\begin{table*}[t]
\centering
\footnotesize
\setlength{\tabcolsep}{4.5pt}
\caption{\textbf{Pass@1 on code generation benchmarks across training settings.} We compare models trained on the \textit{original} data, \textit{SFT} rewrites, and \textit{DECoR} rewrites. For each metric, the best result is in \textbf{bold} and the second best is \underline{underlined}. All runs use 210B training tokens on the Stack or 39B on GitHub.}
\begin{tabular}{ll ccccc}
\toprule
\textbf{Setting} & \textbf{Method}
  & \textbf{HumanEval} & \textbf{HumanEval+}
  & \textbf{MBPP} & \textbf{MBPP+}
  & \textbf{BCB Full} \\
\midrule
\multirow{3}{*}{\textit{1B, Stack (210B)}}
  & Original                  & \underline{18.3} & \underline{15.9} & \underline{36.5} & \textbf{33.9} & \underline{10.6}\\
  & Rewrite (SFT)         & 17.7 & \underline{15.9} &  35.7 & 30.7 & 8.1\\
\cmidrule(l){2-7}
  & \textbf{DECoR}         & \textbf{21.3} & \textbf{17.1} & \textbf{39.2} & \textbf{33.9} & \textbf{21.1}\\
\midrule
\multirow{3}{*}{\textit{30B-A3B, GitHub (39B)}}
  & Original                  & \underline{30.4} & \underline{29.8} & \underline{41.3} & \underline{36.0} & 12.7\\
  & Rewrite (SFT)                   & 29.9 & 28.6 & 39.9 & 35.7 & \underline{13.3}\\
\cmidrule(l){2-7}
  & \textbf{DECoR}         & \textbf{33.5} & \textbf{32.9} & \textbf{53.4} & \textbf{46.6} & \textbf{26.3}\\
\bottomrule
\end{tabular}
\label{tab:main_results}
\end{table*}

\section{Results}
\label{sec:results}
\subsection{Main Evaluation Results}

We compare our method with two baselines using pass@1 on the function-level code generation benchmarks HumanEval~\citep{humaneval}, MBPP~\citep{austin2021mbpp}, and BigCodeBench~\citep{zhuo2025bigcodebench}. The two baselines are (1) the \textbf{Rewrite (SFT) Baseline}, which rewrites the pre-training (PT) data using an SFT model, and (2) the \textbf{Original Baseline}, which uses PT data without any rewriting. We provide results for all rewriting experiments in Table~\ref{tab:main_results}.

\begin{figure*}[t]
    \centering
    \includegraphics[width=0.9\textwidth]{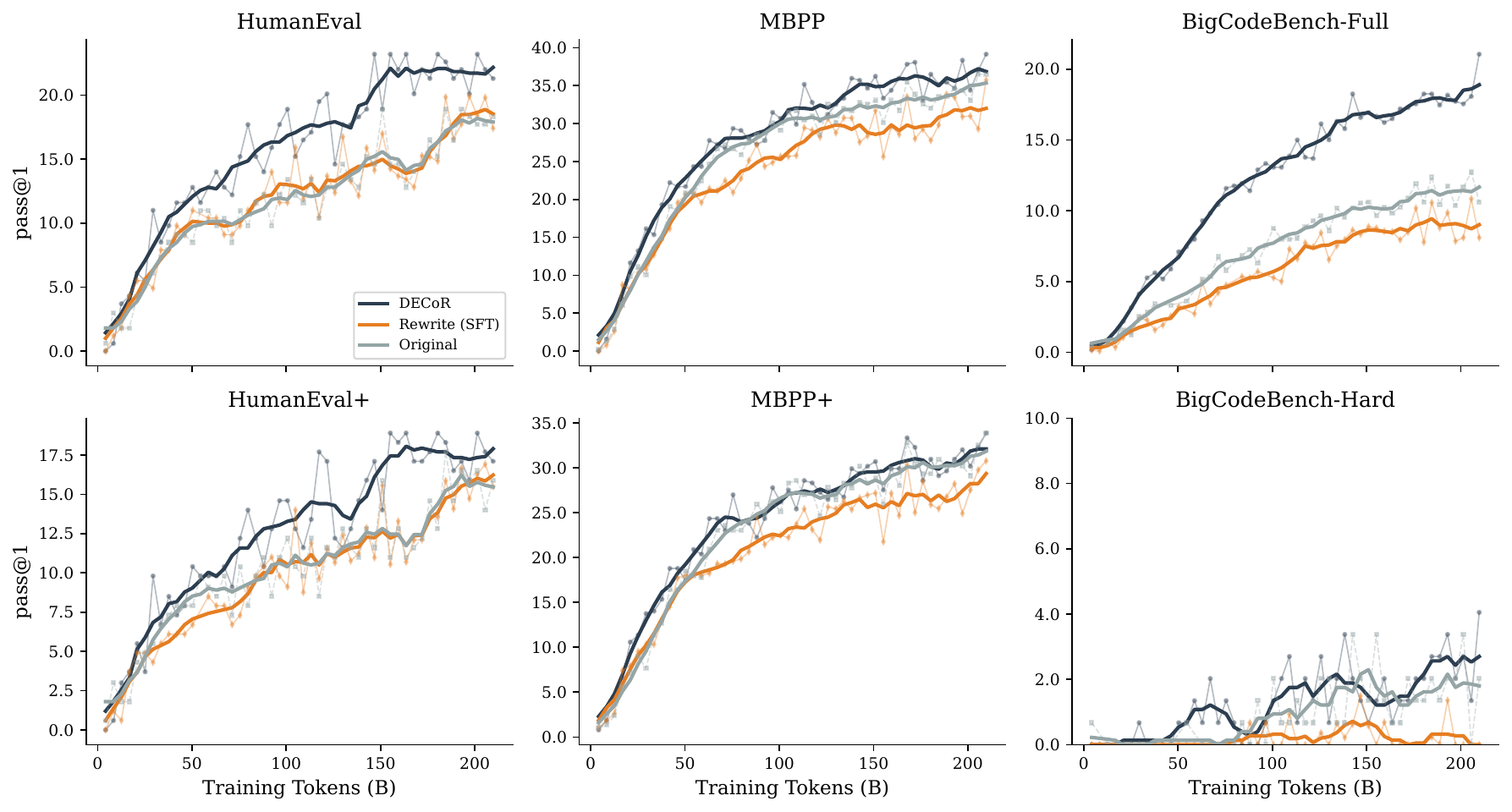}
    \caption{
        \textbf{Pass@1 during pre-training of the 1B models on the Stack.} All three runs use the same token budget. Curves show HumanEval(+), BigCodeBench (Hard and Full), and MBPP(+), with a running average over five checkpoints.
    }
    \label{fig:main_results}
\end{figure*}

\paragraph{Rewriter validation.}
SFT and DECoR receive similar mean discipline rewards on the rewriter validation set (99.4 and 99.2 on a 100-point scale). The larger difference is in the judge's assessment of the comments, where DECoR scores 91.4 and SFT scores 78.7 (Table~\ref{tab:rl_results}). We then evaluate the models trained on these corpora.

\paragraph{Comparing models at a fixed token budget.}
The largest gains appear on BigCodeBench-Full (Table~\ref{tab:main_results}). At 210B tokens on the Stack, the 1B DECoR model reaches 21.1\% pass@1, compared with 10.6\% for Original and 8.1\% for SFT. At 39B tokens on GitHub, the 30B-A3B model reaches 26.3\% with DECoR, compared with 12.7\% for Original and 13.3\% for SFT. The SFT baseline thus falls below Original on the Stack and slightly exceeds it on GitHub. On the smaller benchmarks, gains vary: for instance, the 1B DECoR and Original models tie on MBPP+. Appendix~\ref{app:matched-epochs} compares the 1B models after similar numbers of passes over the Stack (Table~\ref{tab:matched-epochs}).

\section{Case Studies}

\begin{figure*}[t]
\centering
\begin{subfigure}[t]{0.32\textwidth}
    \centering
    \includegraphics[width=\textwidth]{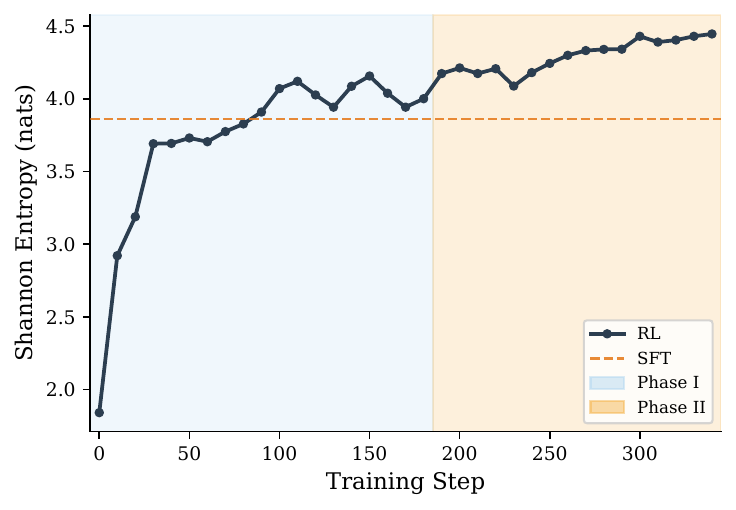}
    \caption{
        \textbf{Comment Vocabulary Entropy} 
    }
    \label{fig:comment_entropy}
\end{subfigure}
\hfill
\begin{subfigure}[t]{0.32\textwidth}
    \centering
    \includegraphics[width=\textwidth]{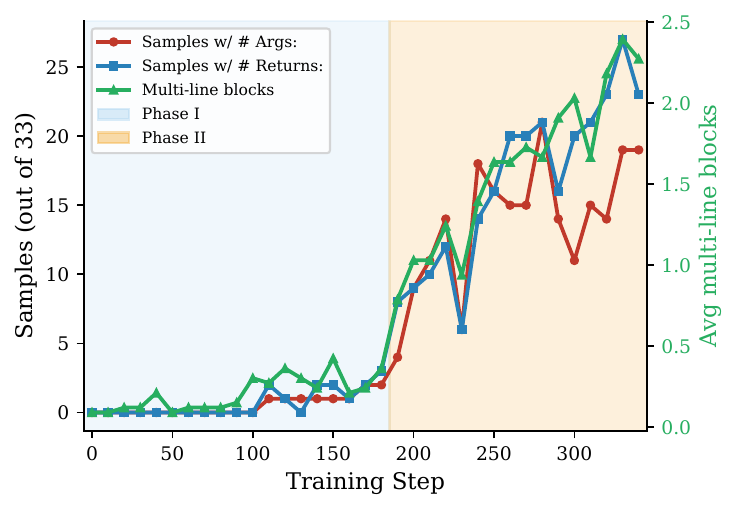}
    \caption{
        \textbf{Structural Comment Patterns}
        }
    \label{fig:comment_pattern}
\end{subfigure}
\hfill
\begin{subfigure}[t]{0.32\textwidth}
    \centering
    \includegraphics[width=\textwidth]{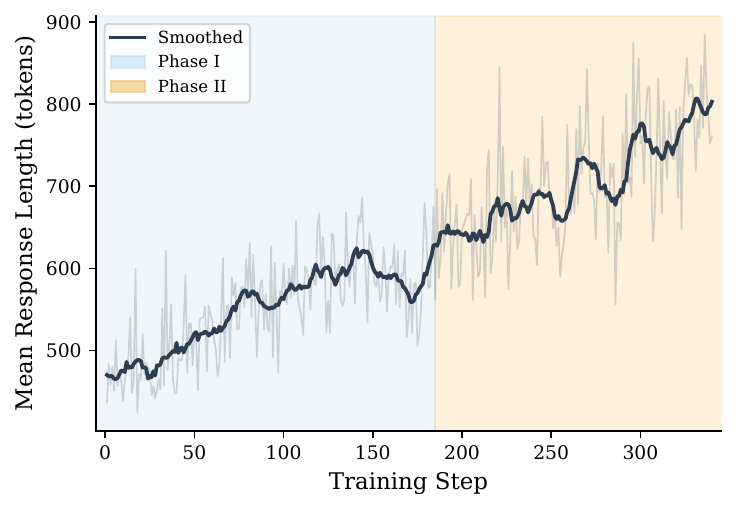}
    \caption{
        \textbf{Response Length}
    }
    \label{fig:comment_length}
\end{subfigure}
\caption{\textbf{The 1.5B comment rewriter during RL training.}
    \textbf{(a)} We compute the Shannon entropy of comment tokens (nats) in each rewrite and average over 33 samples at each checkpoint. The dashed line shows the SFT baseline.
    \textbf{(b)} The left axis shows separate counts for rewrites containing \texttt{\# Args:} and \texttt{\# Returns:}. The right axis gives the mean number of blocks of four or more consecutive comment lines per rewrite.
    \textbf{(c)} The full response, including code and comments, grows from about 500 to 800 tokens on average. Shading marks the two phases of RL training.}
\label{fig:comment_evolution}
\end{figure*}

\begin{figure*}[t]
    \centering
    \begin{subfigure}[b]{0.24\textwidth}
        \includegraphics[width=\textwidth]{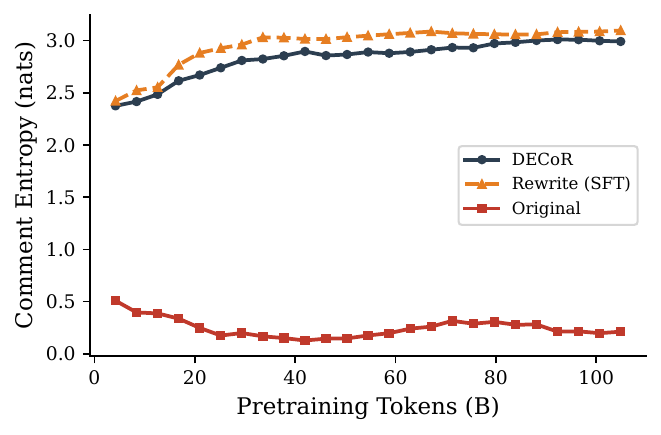}
        \caption{HE -- Comment Entropy}
        \label{fig:humaneval_entropy}
    \end{subfigure}
    \hfill
    \begin{subfigure}[b]{0.24\textwidth}
        \includegraphics[width=\textwidth]{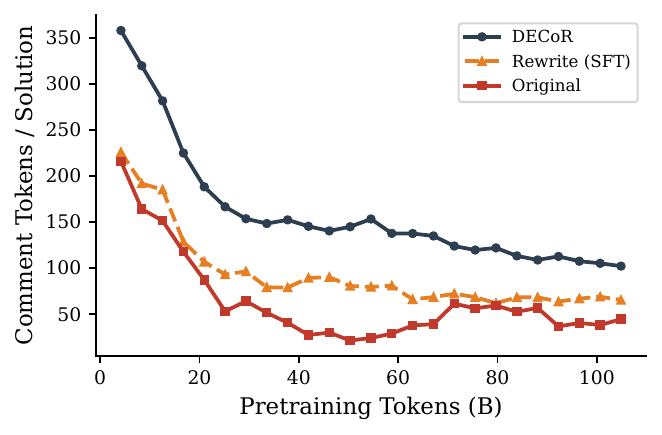}
        \caption{HE -- Comment Tokens}
        \label{fig:humaneval_n_tokens}
    \end{subfigure}
    \hfill
    \begin{subfigure}[b]{0.24\textwidth}
        \includegraphics[width=\textwidth]{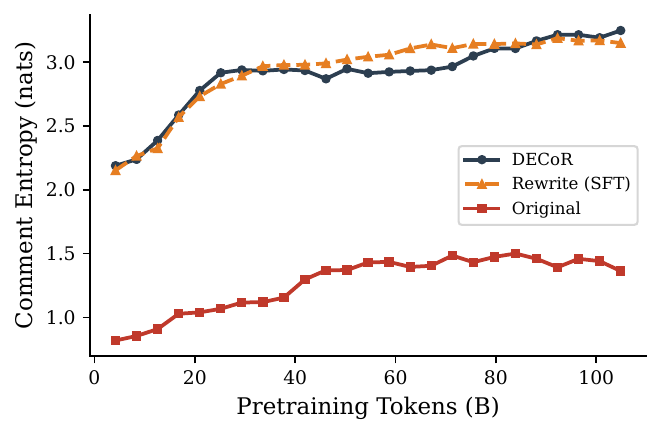}
        \caption{BCB -- Comment Entropy}
        \label{fig:bigcodebench_entropy}
    \end{subfigure}
    \hfill
    \begin{subfigure}[b]{0.24\textwidth}
        \includegraphics[width=\textwidth]{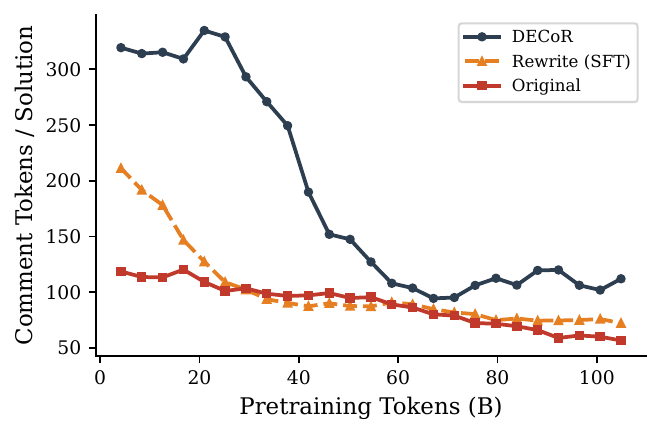}
        \caption{BCB -- Comment Tokens}
        \label{fig:bigcodebench_n_tokens}
    \end{subfigure}
    \caption{\textbf{Comments in solutions generated by the three downstream 1B models.} The horizontal axis gives billions of pre-training tokens on the original, SFT-rewritten, or DECoR-rewritten Stack corpus. On HumanEval (HE) and BigCodeBench-Full (BCB), we measure the entropy (nats) \textbf{(a, c)} and token count \textbf{(b, d)} of the text in \texttt{\#} comment lines. Both metrics are averaged over solutions, with zero for solutions without comments. Curves show five-checkpoint moving averages.}
    \label{fig:comment_analysis}
\end{figure*}

Section~\ref{sec:rl_behavior} tracks the rewriter during RL training. Sections~\ref{sec:gen_cmt_pt} and~\ref{sec:downstream-comment-quality} examine the comments that downstream models generate and how accurately they describe the code.

\subsection{Analysis of RL Rewriter Behavior}\label{sec:rl_behavior}

Figure~\ref{fig:comment_evolution} shows how the generated comments change over RL training. The rewriter does not output thinking tokens during training.

\paragraph{RL leads to the emergence of diverse generated comments.}
As shown in Figure~\ref{fig:comment_entropy}, the token entropy of generated comments evolves through three distinct stages: rapid improvement, plateauing, and continued steady growth. Notably, the final stage coincides with the emergence of pseudo-docstring comments (Figure~\ref{fig:comment_pattern}), suggesting increasingly structured and informative annotations. In contrast, SFT produces comments with lower token entropy and lacks both pseudo-comment lines and multi-line comments, indicating a more constrained output distribution.

While higher entropy does not directly guarantee improved pre-training performance, it suggests two desirable properties: a reduced tendency toward comment hallucinations and more thorough code explanations. These trends are further supported by the steady increase in response length on the training set, consistent with the generation of richer annotations as RL training progresses.

\begin{table*}[t]
\centering
\normalsize
\setlength{\tabcolsep}{3pt}
\begin{tabular*}{\linewidth}{@{\extracolsep{\fill}}lrrrrrrrr@{}}
\toprule
& \multicolumn{4}{c}{Fable 5.1} & \multicolumn{4}{c}{GPT-5.6-sol (xhigh)} \\
\cmidrule(lr){2-5}\cmidrule(l){6-9}
Corpus & Corr. $\uparrow$ & Read. $\uparrow$ & Non-triv. $\uparrow$ & Error rate $\downarrow$ & Corr. $\uparrow$ & Read. $\uparrow$ & Non-triv. $\uparrow$ & Error rate $\downarrow$ \\
\midrule
Original & 4.33 & 3.54 & 1.99 & 50/506 (9.9\%) & \underline{4.10} & 3.80 & 2.21 & 82/514 (16.0\%) \\
SFT & \underline{4.53} & \underline{4.01} & \textbf{2.66} & \underline{35/689 (5.1\%)} & 3.96 & \underline{3.88} & \textbf{2.55} & \underline{93/683 (13.6\%)} \\
DECoR & \textbf{4.67} & \textbf{4.12} & \underline{2.42} & \textbf{26/525 (5.0\%)} & \textbf{4.30} & \textbf{3.98} & \underline{2.51} & \textbf{63/543 (11.6\%)} \\
\bottomrule
\end{tabular*}
\caption{Comment quality on 100 BigCodeBench tasks for 1B models pre-trained on the original files, SFT rewrites, or DECoR rewrites. We sample tasks for which each model generates at least three comment lines in a solution body of at most 3,000 characters. We average correctness, readability, and non-triviality scores (0--5) over solutions and report the fraction of comments each judge marks incorrect. Within each column, \textbf{bold} marks the best result and \underline{underlining} the second best ($\uparrow$ higher is better, $\downarrow$ lower is better). Appendix~\ref{app:prompt} gives the scoring prompt in Figure~\ref{fig:downstream-comment-prompt}.}
\label{tab:downstream-comment-quality}
\end{table*}

\begin{table*}[!t]
\centering
\normalsize
\setlength{\tabcolsep}{4pt}
\lstset{basicstyle=\small\ttfamily,columns=fullflexible,keepspaces=true,showstringspaces=false,breaklines=true}
\begin{tabular*}{\linewidth}{@{\extracolsep{\fill}}lp{0.39\linewidth}p{0.48\linewidth}@{}}
\toprule
Corpus & Generated comment & Corresponding code \\
\midrule
Original & \raggedright \lstinline!# Create a queue of strings of length string_length! & \raggedright \lstinline!queue = collections.deque(random.choices(LETTERS, k=string_length))! \tabularnewline
\addlinespace[0.5em]
SFT & \raggedright \lstinline!# Generate random string of specified length using random.choices()!\par
\lstinline!# This creates a random permutation of the available letters! & \raggedright \lstinline!string = ''.join(random.choices(LETTERS, k=string_length))).lower()! \tabularnewline
\addlinespace[0.5em]
DECoR & \raggedright \lstinline!# Generate a random string of the specified length! & \raggedright \lstinline!random_string = ''.join(random.choice(LETTERS) for _ in range(string_length))! \tabularnewline
\bottomrule
\end{tabular*}
\caption{Comments and corresponding code generated by the three 1B models on \mbox{BigCodeBench/335}. Each row identifies the model by its pre-training corpus. The extra closing parenthesis appears in the SFT row.}
\label{tab:downstream-comment-example}
\end{table*}

\subsection{Analysis of Pre-Trained Model Predictions}\label{sec:gen_cmt_pt}

To better understand the relationship between comment generation and code quality, we analyze the predicted solutions of pre-training checkpoints on HumanEval and BigCodeBench, with results shown in Figure~\ref{fig:comment_analysis}.

\paragraph{Comments in downstream solutions.}
As shown in Figures~\ref{fig:humaneval_entropy} and~\ref{fig:bigcodebench_entropy}, checkpoints pre-trained on data rewritten by either the SFT rewriter or the RL-trained rewriter exhibit substantially higher comment entropy than those trained on the original data. This indicates that beyond producing code solutions, these checkpoints also generate more diverse comments. However, checkpoints trained on SFT-rewritten data do not substantially outperform the no-rewriting baseline, suggesting that comment diversity alone is insufficient to improve code quality.

On HumanEval, the models generate fewer comment tokens per solution as pre-training progresses (Figure~\ref{fig:humaneval_n_tokens}). The model trained on DECoR rewrites pulls ahead of both baselines on HumanEval as its solutions devote fewer tokens to comments (Figures~\ref{fig:main_results} and~\ref{fig:humaneval_n_tokens}). On BigCodeBench, the comment counts follow a different trajectory (Figure~\ref{fig:bigcodebench_n_tokens}). Neither curve tells us whether an individual comment explains the code correctly. The corpus comparisons in Section~\ref{sec:results} also leave comment content, length, and file repetition coupled. We therefore examine the generated comments directly.

    

\subsection{Comment Quality in Generated Solutions}
\label{sec:downstream-comment-quality}

We compare 1B models after 105B tokens of pre-training on the original Stack, SFT rewrites, or DECoR rewrites. For each of 100 BigCodeBench tasks, we evaluate one solution per model. Fable 5.1 and GPT-5.6-sol (xhigh) independently score the 300 solutions in random order, with model identities hidden. The judges rate the comments for accuracy, readability, and non-triviality. The last criterion asks whether a comment explains a step or its purpose beyond simply restating the code. Two authors independently review 30 solutions and agree in 28 cases on whether the solution contains an incorrect comment (Cohen's $\kappa=.79$).

According to Table~\ref{tab:downstream-comment-quality}, both judges give the highest mean correctness and readability scores to the model trained on DECoR rewrites and the highest mean non-triviality score to the model trained on SFT rewrites. In paired comparisons of comment correctness, Fable rates the DECoR model higher on 35 tasks and the no-rewriting baseline higher on 11. GPT rates the DECoR model higher on 31 tasks and the baseline higher on 23. Each judge assigns equal scores on the remaining tasks (Appendix~\ref{app:downstream-comment-tests}).

According to Table~\ref{tab:downstream-comment-example}, \mbox{BigCodeBench/335} asks for the frequency of each letter in a random string. The model trained on the original files describes a queue of strings of the requested length. Its code puts that many individual letters in the queue. In the SFT row, the comment calls the sample a ``random permutation,'' although \texttt{random.choices} draws with replacement and can repeat letters. In the DECoR row, the code draws one letter per position and joins the letters into a string of the requested length, as the comment says.

\section{Related Work}


\paragraph{Code Comments for Mid-Training and Post-Training.}
\citet{movshovitz-attias-cohen-2013-natural} predict comments from code and surrounding text. CodeXGLUE includes a code summarization task~\citep{lu2021codexglue}.
Early efforts, such as those of~\citet{yin2018learning}, focused on mining aligned pairs of code and natural language from developer forums like Stack Overflow.
For continued pre-training, \citet{song2024code} copy the source code during decoding and generate only the comments. This preserves the code by construction.

Similar recognition has led to methods for programmatically improving the data during mid-training and post-training.
\citet{jain2023llm} use an LLM to split contest solutions into functions and check the rewritten programs against the original test cases.
\citet{zhang2025learning} use reinforcement learning during mid-training to learn action abstractions and evaluate their method on code generation.

We compare how supervised and RL-trained rewriters affect downstream models trained from scratch on the resulting corpora.

\paragraph{Refining Non-Code Pre-Training Data.}

The emphasis on improving code data quality mirrors a broader trend in general-purpose LLM development. Recent work has explored rewriting or transforming web-scale corpora to improve data efficiency. \citet{maini2024rephrasing} study web ``rephrasing'' as a way to enhance the utility of pre-training data. Building on a similar ``recycling'' perspective, \citet{nguyen2025recycling} propose methods for improving both the quality and quantity of pre-training data by recycling web content, while \citet{yu2026repro} focus on training models to faithfully recycle web data.

The Kimi K2 report compares ten rephrasings of each source passage with ten passes over the same text~\citep{team2025kimi}. \citet{wang2025thinking} improve LLM training efficiency by augmenting text data with reasoning trajectories. Similarly, \citet{hao2025reformulation} introduce Massive Genre-Audience (MGA) reformulation, a lightweight and scalable augmentation method inspired by synthetic data generation. Finally, \citet{kim2026dataefficientpretrainingscalingsynthetic} show that mixing web data with synthetic rephrases improves in-distribution validation loss, and further demonstrate better scaling when synthetic generations from the same source document are treated as one long ``megadocument'' rather than many short documents.

Our work is situated within this larger context and differs from these efforts as we study code pre-training data.

\section{Conclusion}

We present DECoR, a pipeline for rewriting code pre-training data by enriching it with higher-quality comments using a 1.5B model trained with reinforcement learning. During training, DECoR rewards informative comments and penalizes changes to normalized Python. Results from experiments on 1B and 30B-A3B models demonstrate consistent improvements over both SFT and no-rewriting baselines across multiple code generation benchmarks. Our analysis further supports the hypothesis that natural language comments serve as effective supervision signals, improving the quality of code pre-training data and leading to stronger model performance. We hope DECoR offers a practical and scalable direction for data-centric improvements in code LLM pre-training.
\section*{Limitations}

Our study covers a limited range of model and dataset sizes. Whether model behavior changes at larger scales remains a question for future work. Both pre-training corpora and all downstream evaluations use only Python. Whether the gains transfer to languages with different documentation conventions remains open. Our work is also limited by our choice of base model for the rewriter, which was guided by inference throughput constraints.
\section*{Ethics Statement}

We use Python files from the Stack and public GitHub repositories. Claude 3.7 Sonnet generates the reference comments and scores candidate rewrites during reinforcement learning. For the downstream study, Fable 5.1 and GPT-5.6-sol independently score comments with model identities hidden. Two authors independently review 30 of the 300 solutions (Section~\ref{sec:downstream-comment-quality}). Rewritten files can contain inaccurate comments or changes in program behavior.

\section*{AI Assistance Disclosure}

We use AI tools to assist with writing and editing the manuscript, checking references, and running code. The authors rigorously review all AI-assisted work, including the manuscript text, references, and code execution outputs. The authors take responsibility for the final manuscript and reported results.

\section*{Acknowledgments}

We thank Dr. Qian Liu for supervising the early development of this idea. We also thank Fengyu Cai, Sheng Lu, Xinyi He, Terry Yue Zhuo, and members of the SARDINE lab at Instituto de Telecomunicações and Instituto Superior Técnico for their suggestions for improving the paper.


\bibliography{custom}

\appendix

\section{Prompts}\label{app:prompt}

Figure~\ref{fig:request_prompt} shows the rewriting prompt used during training and inference, with the numbered instructions in their original wording. Figure~\ref{fig:judge_prompt} gives the reference-based judging prompt. We rescale the judge's score to the interval $[0,1]$ for the training reward. For the downstream evaluation in Table~\ref{tab:downstream-comment-quality}, the two judges use the rubric in Figure~\ref{fig:downstream-comment-prompt}. Each judge sees only the generated function body and its comments.

\begin{figure*}[htbp]
\begin{AIBox}{Input}

\parbox[h]{\textwidth}{{\small \bf System Prompt:} \scriptsize\begin{alltt}
You are a smart software engineer. Please refine or generate comments of the python code given below:\\\\
1. Your generated comments should explaining well the corresponding lines below.\\
2. You should generate comments that are concise and to the point.\\
3. You should be able to infer operation choices and include them in the comments.\\
4. You comments within a function should correlate to each other and thus representing the planning of the function/class.\\
5. You should use seperate lines for comments other than code lines.\\
6. You should only edit/add comments and should not edit other code lines.\\
7. You should only edit/add comments that start with \#, but shouldn't edit/add docstrings for the functions/methods and classes.
\\\\
Please include your improved code beginning with "```python" and ending with "```".
Note that you should only improve the comments without changing the actual code.\\
\end{alltt}}\\

\parbox[h]{\textwidth}{{\small \bf Query Prompt:} \scriptsize\begin{alltt}
Here is the code before rewriting:\\\\
```python\\
\textcolor{blue}{\{code\}}\\
```\\
\end{alltt}}\\
\end{AIBox}
	\caption{Prompt for generating rewrites with LLMs and for training and running the rewriter.}\label{fig:request_prompt}
\end{figure*}

\begin{figure*}[htbp]
\begin{AIBox}{LLM-based Judge}

\parbox[h]{\textwidth}{{\small \bf System Prompt:} \scriptsize\begin{alltt}
You are a precise and rigorous software engineer tasked with evaluating the quality of code comments generated or rewritten by a model.\\\\
You will compare a model-rewritten file (including code and comments) against a human-rewritten reference version. Your job is to assess whether the model’s comments are accurate, concise, and reflect the same intent as the reference.\\\\
\#\# EVALUATION CRITERIA:\\
Score the model’s code comments on the following dimensions:\\\\
1. **Correctness**: Do the comments accurately explain the corresponding lines of code?\\
2. **Conciseness**: Are they brief but informative, avoiding redundancy?\\
3. **Inference**: Do they capture not just what the code does, but why?\\
4. **Cohesion**: Are the comments consistent and reflect structured planning?\\
5. **Alignment with Reference**: Do they preserve the depth, clarity, and meaning of the human-written version?\\\\
\#\# SCORING INSTRUCTIONS:\\
Assign a score from 0 to 5:\\
- 0: Comments are incorrect, misleading, or absent.\\
- 1: Mostly incorrect or superficial; poor quality.\\
- 2: Partial overlap, but vague or lacking depth.\\
- 3: Generally correct; conveys core meaning with room for improvement.\\
- 4: Good quality and mostly aligned with the reference.\\
- 5: Excellent; near-perfect match in clarity, correctness, and intent.\\
\end{alltt}}\\

\parbox[h]{\textwidth}{{\small \bf Query Prompt:} \scriptsize\begin{alltt}
You are given two versions of the same rewritten Python file. Each version includes both code and comments.\\\\
1. **Reference Version (Human-Rewritten Python File)**:
\textcolor{blue}{\{reference\_code\}}\\\\
2. **Model-Generated Version (Model-Rewritten Python File)**:
\textcolor{blue}{\{model\_code\}}\\\\
Your task is to evaluate the quality of the model’s comments by comparing them against the human-written reference version. Focus only on the comments — assume the code behavior is functionally the same.\\\\
\#\#\# Output Format:\\
Respond with a single line:\\
`Score: X` (where X is an integer from 0 to 5)\\\\
Scoring guide:\\
- 0 = Comments are wrong, missing, or misleading.\\
- 1 = Mostly incorrect or weak, low relevance.\\
- 2 = Some overlap, but vague or structurally flawed.\\
- 3 = Reasonable quality; captures most of the key intent.\\
- 4 = Strong and mostly aligned with the reference.\\
- 5 = Excellent — precise, concise, and clearly matches the reference in meaning and structure.\\
\end{alltt}}\\
\end{AIBox}
	\caption{Prompt for the judge that supplies the rewriter's training reward.}\label{fig:judge_prompt}
\end{figure*}

\begin{figure*}[!t]
\begin{AIBox}{Downstream comment evaluation}
\lstset{basicstyle=\footnotesize\ttfamily,columns=fullflexible,keepspaces=true,showstringspaces=false,frame=none,numbers=none,breaklines=true,breakatwhitespace=true,breakindent=0pt,aboveskip=2pt,belowskip=3pt}
\textbf{System Prompt}
\begin{lstlisting}
You are a precise and rigorous software engineer evaluating the quality of the `#` comments inside a Python function body.
Judge ONLY the comments. Assume the code is fixed; do not judge whether the code is correct or complete.
A comment is INCORRECT if it describes something the code below it does not do, names the wrong operation/API/variable, or states a wrong reason.
A comment is TRIVIAL if it merely restates the code token-by-token (e.g. `# increment i` above `i += 1`).
\end{lstlisting}
\textbf{Query Prompt}
\begin{lstlisting}
```python
{code}
```

Count the `#` comments and evaluate them. Respond in exactly this format and nothing else:

n_comments: <int>
n_incorrect: <int>
correctness: <0-5>   (5 = every comment accurately describes the code below it; 0 = mostly wrong/misleading)
non_trivial: <0-5>   (5 = comments explain intent, steps or reasons; 0 = pure restatement of code)
readability: <0-5>   (5 = the comments would help a developer read this function; 0 = noise)
worst_comment: <quote the single most problematic comment, or NONE>
\end{lstlisting}
\end{AIBox}
\caption{Reference prompt for the evaluation in Table~\ref{tab:downstream-comment-quality}. The judges score one function body (\texttt{\{code\}}) at a time. The error rate is $\sum\texttt{n\_incorrect}/\sum\texttt{n\_comments}$ for each judge and model.}
\label{fig:downstream-comment-prompt}
\end{figure*}

\section{Effect of Swallow on Coding Ability}
\label{app:swallow_degradation}
\begin{figure}[ht]
  \centering
  \includegraphics[width=\linewidth]{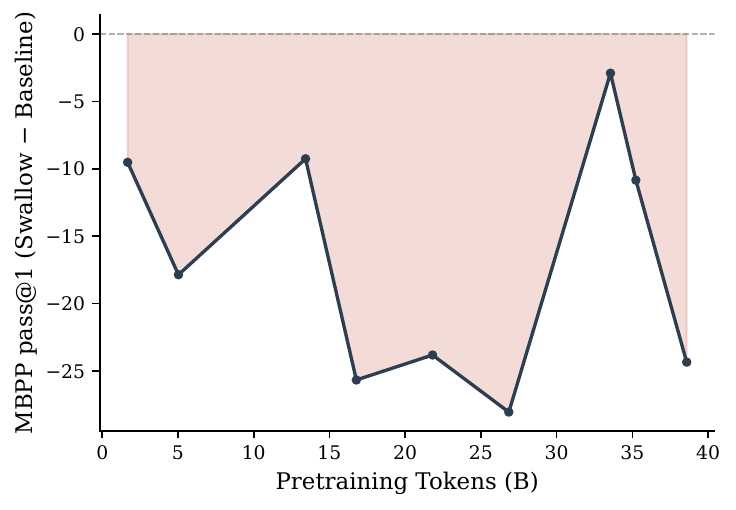}
  \caption{
    MBPP-Base pass@1 score difference between models trained on our original GitHub data and on data rewritten with Swallow~\citep{fujii2026swallow}.
    The $x$-axis reports the total number of pre-training tokens
    in billions.
  }
  \label{fig:mbpp_swallow_degradation}
\end{figure}

A natural concern when pre-training a language model on
domain-specific corpora is whether coding ability is preserved. One of our early experiments investigates this question using \textbf{Swallow}~\citep{fujii2026swallow}, which prompts an LLM to rewrite the pre-training code data. Figure~\ref{fig:mbpp_swallow_degradation} plots the per-checkpoint score difference for MBPP-Base using our internally collected GitHub data. We compare training on the original data with training on the Swallow rewrites.
A negative value indicates that Swallow yields a
\emph{lower} MBPP score at the same token budget.
Across all checkpoints, the difference is
predominantly negative, demonstrating that pre-training
with data rewritten using Swallow can degrade coding ability relative to our baseline.

\section{Training Details}\label{app:training_details}

\paragraph{Reinforcement Learning.}
For RL training, our final dataset contains 6,240 training samples and 300 test samples.
We train the rewriter with GRPO for 6,500 steps, using 8 rollouts per prompt, with top-p=1 and temperature=1 during training, and top-p=0.95 and temperature=1 during validation.
The actor learning rate is $1 \times 10^{-6}$. Both the training batch size and the PPO mini-batch size are 64.
We use $\gamma=1$, $\lambda=1$, and a maximum sequence length of 16,384 tokens without entropy loss or KL loss.

\paragraph{Supervised Fine-Tuning Baseline.}
We train our SFT-based rewriter for 6 epochs, with a batch size of 64. We use AdamW with a cosine warmup, a learning rate of $1 \times 10^{-5}$, betas of $[0.9,0.95]$, and a weight decay of $0.01$.

\paragraph{Pre-Training Hyperparameters.}
We use learning rates of $4 \times 10^{-4}$ and $2 \times 10^{-5}$ for the 1B and 30B-A3B models, respectively.
While the 1B model is trained with a maximum sequence length of 32,768 and a batch size of 128, the 30B-A3B model uses a maximum sequence length of 8,192 and a batch size of 256.

\paragraph{Tokens per epoch.} Table~\ref{tab:token_counts} gives the corpus sizes used to convert training tokens into passes over the source files. Appendix~\ref{app:matched-epochs} uses this conversion to select checkpoints for the 1B comparison.

\begin{table}[H]
    \centering
    \footnotesize
    \setlength{\tabcolsep}{3.5pt}
    \caption{Tokens per pass over the Python files from the Stack~\citep{Kocetkov2022TheStack} and our GitHub corpus, before and after rewriting.}
    \begin{tabular}{lrrr}
    \toprule
    \multirow{2}{*}{\textbf{Dataset}} & \multirow{2}{*}{\textbf{Before}} & \multicolumn{2}{c}{\textbf{After Rewriting}} \\
    \cmidrule(lr){3-4}
     & & \textbf{w/ SFT R.} & \textbf{Ours (DECoR)} \\
    \midrule
    The Stack         & 22.4B & 24.9B & 32.0B \\
    GitHub (Internal) &  9.7B & 10.8B  & 21.0B \\
    \bottomrule
    \end{tabular}
    \label{tab:token_counts}
\end{table}
\section{Code Preservation during Corpus Rewriting}
\label{app:preservation}

At corpus scale, we write the code block produced by the rewriter without requiring it to match the input's normalized Python. For files processed in chunks, we reassemble the rewritten chunks and copy any chunk that exceeds the input limit unchanged. A rewrite that changes executable code can therefore enter the pre-training corpus.

\begin{table}[H]
\centering
\begin{tabular}{lrr}
\toprule
 & SFT & DECoR \\
\midrule
Mean discipline reward ($\uparrow$) & \underline{94.8} & \textbf{96.5} \\
\bottomrule
\end{tabular}
\caption{Mean discipline reward on 20,000 files sampled from the Stack~\citep{Kocetkov2022TheStack}, expressed on a 0--100 scale.}
\label{tab:disc_wild}
\end{table}

Table~\ref{tab:disc_wild} summarizes the discipline reward on a sample of 20,000 Stack files. DECoR's 96.5 is the mean reward multiplied by 100. A file with a single changed region still receives 0.9, so this mean does not tell us the fraction of files with zero edits. The execution benchmarks test solutions generated by the downstream models. Individual pre-training files may depend on other modules or packages, and we do not execute them to establish equivalence.

\section{Distribution Shifts Induced by Rewriting}\label{distribution_shift}

We pre-train models on a single dataset, rewritten or not, without mixing it with other datasets. While this strategy tests dataset quality improvements directly, rewriting unavoidably introduces distribution shifts into pre-training data. 

The 1B checkpoints pre-trained on rewritten Stack data~\citep{Kocetkov2022TheStack} generate empty solutions with the standard EvalPlus prompt~\citep{evalplus}. Therefore, we convert the prompt to a function-head-docstring format following HumanEval~\citep{humaneval}.
\section{Comparison with StarCoderBase}

\begin{table*}[t]
\centering
\footnotesize
\setlength{\tabcolsep}{4.5pt}
\caption{Training tokens and Python pass@1 (\%). StarCoderBase-3B scores come from the \href{https://evalplus.github.io/leaderboard.html}{EvalPlus leaderboard}~\citep{evalplus}, and StarCoderBase-15.5B scores come from Table~12 of \citet{li2023starcoder}. A dash marks a token count or score that the cited source does not report.}
\begin{tabular}{lrrrrrr}
\toprule
Model & Total tokens & Python tokens & HumanEval & HumanEval+ & MBPP & MBPP+ \\
\midrule
StarCoderBase-3B & 1T & -- & 17.7 & 15.9 & -- & -- \\
DECoR-1B (Ours) & 210B & 210B & 21.3 & 17.1 & 39.2 & 33.9 \\
\midrule
StarCoderBase-15.5B & 1T & -- & 30.4 & -- & 49.0 & -- \\
DECoR-30B-A3B (Ours) & 39B & 39B & 33.5 & 32.9 & 53.4 & 46.6 \\
\bottomrule
\end{tabular}
\label{tab:base_model_results}
\end{table*}

BigCode reports total multilingual tokens for its \href{https://huggingface.co/bigcode/starcoderbase-3b}{3B} and \href{https://huggingface.co/bigcode/starcoderbase}{15.5B} models. Its 3B card gives 21.46\% on HumanEval. Table~\ref{tab:base_model_results} uses EvalPlus for both 3B HumanEval scores to keep the evaluation protocol consistent. Table~\ref{tab:main_results} compares the rewriting conditions at matched training budgets.

\section{Rationale for the Comment-Quality Judge}
\label{app:judge-rationale}

Our rewriting judge evaluates comments along five complementary dimensions:
\textit{correctness}, \textit{conciseness}, \textit{inference},
\textit{cohesion}, and \textit{alignment}. We selected these dimensions
to operationalize the supervisory value of comments for code
pre-training, rather than to reward comment length or surface fluency
alone.

\paragraph{Correctness.}
A comment must faithfully describe the behavior of the associated code.
Incorrect comments create a misleading NL--PL correspondence and can
therefore introduce harmful supervision during pre-training. Correctness
is thus the primary requirement for a useful rewritten comment.

\paragraph{Conciseness.}
Comments should add information beyond code tokens without restating
obvious syntax or producing verbose natural language. This criterion
discourages the rewriter from maximizing the reward by merely increasing
comment length and favors information-dense explanations that fit the
token budget of pre-training data.

\paragraph{Inference.}
High-value comments often explain intent, design choices, preconditions,
or consequences that are not directly recoverable from local syntax.
We include inference to reward comments that expose this latent semantic
structure, thereby strengthening the natural-language supervision
associated with the code.

\paragraph{Cohesion.}
Code files commonly contain multiple comments whose usefulness depends
on whether they form a coherent explanation of the surrounding program.
The cohesion criterion evaluates whether rewritten comments are
consistent with one another and collectively reflect the control flow
or logical structure of the code, rather than appearing as isolated
line-level annotations.

\paragraph{Alignment.}
Finally, the rewritten comments should remain grounded in the original
code and preserve the useful intent expressed in the reference
documentation when it is available. Alignment discourages unsupported
hallucinations and excessive reframing, while allowing the rewriter to
make the explanation clearer, more complete, or more structured.

Together, these dimensions separate comment quality from comment
quantity. Correctness and alignment ensure that the generated
NL--PL signal remains trustworthy; conciseness, inference, and cohesion
encourage it to be informative, structured, and useful for learning.
\section{Paired Tests for Downstream Comment Quality}
\label{app:downstream-comment-tests}

For each judge, Table~\ref{tab:downstream-comment-tests} compares DECoR with each baseline on the three scores in Figure~\ref{fig:downstream-comment-prompt}. We use two-sided exact sign tests over the 100 tasks in Section~\ref{sec:downstream-comment-quality}, excluding ties. When comparing DECoR with Original on correctness, Fable gives DECoR 35 wins and 11 losses (54 ties), and GPT gives it 31 wins and 23 losses (46 ties).

\begin{table}[H]
\centering
\small
\setlength{\tabcolsep}{3pt}
\begin{tabular}{@{}llrrr@{}}
\toprule
Judge & Baseline & Corr. & Read. & Non-triv. \\
\midrule
Fable & Original & .0005 & $<.0001$ & $<.0001$\\
      & SFT      & .126 & .281 & .001\\
GPT   & Original & .341 & .036 & $<.0001$\\
      & SFT      & .040 & .708 & .627\\
\bottomrule
\end{tabular}
\caption{Unadjusted $p$-values for DECoR versus each baseline. Both judges give SFT the higher mean non-triviality score.}
\label{tab:downstream-comment-tests}
\end{table}

\clearpage
\section{Comparing Models near Epoch Boundaries}
\label{app:matched-epochs}

How much of the BigCodeBench gap remains when the models see the source files about equally often? We estimate the number of passes over the Stack by dividing the number of training tokens by the corresponding corpus size (22.4B for Original, 24.9B for SFT, and 32.0B for DECoR). For each 1B run, we select the evaluated checkpoint closest to each of the first four epoch boundaries. The checkpoints fall on either side of the exact boundary because evaluations take place at discrete training steps.

\begin{table}[H]
\centering
\footnotesize
\setlength{\tabcolsep}{2.4pt}
\begin{tabular}{@{}c rr rr rr@{}}
\toprule
Target & \multicolumn{2}{c}{Original} & \multicolumn{2}{c}{SFT} & \multicolumn{2}{c}{DECoR} \\
\cmidrule(lr){2-3}\cmidrule(lr){4-5}\cmidrule(l){6-7}
epoch & Tokens & Pass@1 & Tokens & Pass@1 & Tokens & Pass@1 \\
\midrule
1 & 21.0 & 1.6 & 25.2 & 1.5 & 33.6 & \textbf{5.3} \\
2 & 46.1 & 3.3 & 50.3 & 3.2 & 62.9 & \textbf{9.3} \\
3 & 67.1 & 5.4 & 75.5 & 4.7 & 96.5 & \textbf{13.3} \\
4 & 88.1 & 7.3 & 100.7 & 5.3 & 130.0 & \textbf{15.0} \\
\bottomrule
\end{tabular}
\caption{Training tokens consumed (billions) and BigCodeBench-Full pass@1 (\%) for the 1B models near each epoch boundary. Bold marks the highest pass@1 in each row.}
\label{tab:matched-epochs}
\end{table}

Table~\ref{tab:matched-epochs} shows that DECoR leads both baselines at all four checkpoints. Its margin over SFT ranges from 3.8 to 9.7 percentage points. Near the fourth epoch, for example, DECoR reaches 15.0\% pass@1 after 130.0B tokens and SFT reaches 5.3\% after 100.7B. Matching passes thus gives DECoR a larger compute budget because the model reads more tokens per file. This comparison and the fixed-token comparison in Section~\ref{sec:results} both favor DECoR, but neither isolates the contributions of comment content, length, and file repetition.

\end{document}